\documentclass[conference]{IEEEtran}
\usepackage{rss}

\newcommand{\WalkDodgeRate}{75.5\%}
\newcommand{\WalkEventCount}{5{,}019}
\newcommand{\EverydayMotionDodgeRate}{66.8\%}
\newcommand{\DanceDodgeRange}{64.8\%}
\newcommand{\DuckRecoveryTime}{1.4\,s}
\newcommand{\HopRecoveryTime}{2.5\,s}

\newcommand{\HOITaskCompletionRate}{97.1\%}
\newcommand{\LatencyCost}{6.2 percentage points}

\usepackage[numbers]{natbib}
\usepackage{multicol}
\usepackage{colortbl}
\usepackage{pifont}

\newcommand{\RITETitle}{RITE: Reference Interrupts for Time-Critical Evasion in Humanoids}
\hypersetup{
  pdftitle={\RITETitle},
  pdfauthor={Rui Song, Shuyang Shi, Zheyan Xu, Tianshu Wu, Tianxiang Gui, Jingya Wang, Hao Dong, Heng Tao Shen, Yunfan Ren}
}

\IEEEoverridecommandlockouts
\IEEEaftertitletext{\noindent
\begin{minipage}{\textwidth}
    \centering
    \includegraphics[width=\linewidth]{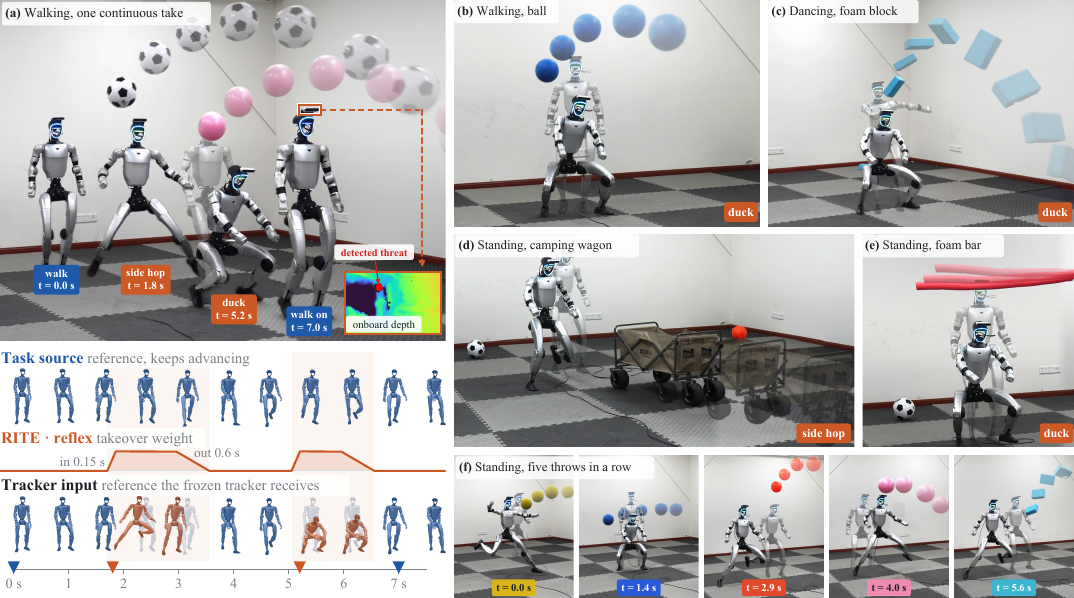}
    \captionof{figure}{
    \textbf{RITE enables a physical Unitree G1 to evade incoming threats during ongoing motion tracking and resume the task reference} using onboard depth (faded overlays show earlier poses and threat positions).
    (a) Continuous walking take with two evasive interrupts and task resumption.
    Evasion of (b) a ball while walking, (c) a foam block while dancing, (d) a camping wagon, (e) a foam bar, and (f) responses to five consecutive throws.
    People handling the wagon and foam bar were removed from (d) and (e) for clarity.
    }
  \label{fig:teaser}
\end{minipage}
\par\vspace{8pt}
}

\title{\RITETitle}
\author{
  \IEEEauthorblockN{Rui Song$^{1,*}$\quad Shuyang Shi$^{1,4,*}$\quad Zheyan Xu$^{1,*}$\quad Tianshu Wu$^{2}$\quad Tianxiang Gui$^{3}$\\
  Jingya Wang$^{3}$\quad Hao Dong$^{2}$\quad Heng Tao Shen$^{1}$\quad Yunfan Ren$^{1,4,\dagger}$}
  \IEEEauthorblockA{$^{1}$Tongji University\quad $^{2}$Peking University\quad $^{3}$ShanghaiTech University\quad $^{4}$WorldMind\\
  $^{*}$Equal contribution\qquad $^{\dagger}$Corresponding author}
}

\begin{document}

\pagestyle{plain}
\maketitle
\thispagestyle{plain}

\begin{abstract}
    Animals can interrupt ongoing activity with an innate protective reflex when danger appears.
    A humanoid facing an incoming threat must detect it, choose an escape, and move clear within the available warning time, while making protection reusable across ongoing tasks without retraining task policies or whole-body controllers.
    We propose Reference Interrupts for Time-Critical Evasion (RITE), a reflex layer between a high-level task source and a frozen whole-body tracker.
    RITE predicts contact from head-mounted depth, gives a protective motion temporary priority independently of task updates, and blends back to the advancing task reference so one frozen tracker executes both motions.
    In simulation, RITE avoids contact without falling in \WalkDodgeRate{} of \WalkEventCount{} frontal walking encounters, \EverydayMotionDodgeRate{} during everyday actions, and \DanceDodgeRange{} across seven held-out dances, transferring to two loco-manipulation policies and two additional frozen trackers (GMT, TWIST2).
    In a broader walking evaluation, joint tracking recovers about \DuckRecoveryTime{} after a duck trigger and \HopRecoveryTime{} after a side-hop trigger.
    Each 100\,ms added to RITE's decision lowers success by \LatencyCost{}, predominantly within the predicted reflex band.
    On a physical Unitree G1, RITE avoided 22 of 30 incoming threats (73.3\%) with zero falls across standing, walking, and dancing.
\end{abstract}

\IEEEpeerreviewmaketitle

\section{Introduction}
\label{sec:intro}
Whole-body motion trackers enable humanoids to execute diverse motions and connect to task sources ranging from kinematic planners and teleoperation to vision--language--action (VLA) models~\citep{luo2026sonic}.
In this architecture, a high-level task controller supplies motion references, while a low-level tracker converts them into joint commands. This separation supports reusable motion execution, but tracking a reference alone does not provide a response to an unexpected incoming threat. Evasion is constrained by the time needed to detect a threat, choose a response, and move clear~\citep{falanga2019fast}. Waiting for the task controller's next update introduces an additional delay, leaving less time to execute an evasive maneuver.

Existing methods often treat evasion as a standalone task, planning evasive footsteps from standing~\citep{cognetti2016real} or learning dedicated evasion policies~\citep{li2026bare,tian2026learning,yang2026pac,zhang2026humanoid}. Runtime safety methods intervene during ongoing motion by filtering reference motions and control outputs~\citep{gadde2026collision,morton2026constrained,yang2026csf} or adapting pretrained trackers~\citep{li2026alert,mohnot2026filter}, but typically focus on constraining the robot's own motion rather than evading fast incoming threats (Sec.~\ref{sec:related}).\space{}
When a threat appears mid-task, however, the robot must decide whether to interrupt a reference that its task controller is still generating. We ask whether the same interruption mechanism can protect different ongoing tasks and return control to each task's advancing reference after the threat passes.

The startle response offers inspiration for rapid intervention: sudden stimuli elicit fast responses~\citep{koch1999neurobiology} that can interrupt ongoing activity~\citep{blumenthal2015presidential} and release prepared movements early~\citep{valls1999patterned}.
Inspired by this mechanism, we propose \emph{Reference Interrupts for Time-Critical Evasion} (RITE), a reflex layer between task reference generation and whole-body tracking (Fig.~\ref{fig:teaser}).
We hypothesize that interrupting this shared interface enables pre-contact evasion and tracking recovery across diverse ongoing tasks without retraining the task controller or tracker{}. We expect gains to be concentrated in the \emph{reflex band}---warning intervals too short for the task controller to respond and move clear yet long enough for an onboard-triggered escape (Sec.~\ref{sec:problem}). Even if tracking recovers after lateral displacement, task completion still depends on the upstream policy.
Independently of task updates, RITE combines collision prediction, escape selection, and learned reference correction to follow a prepared maneuver while the task reference keeps advancing, then blends back to the task's current phase.

The main contributions of this work are summarized as follows:
\begin{enumerate}
    \item A modular reflex-layer architecture that integrates reactive evasion at the motion-reference interface while keeping the task controller and the tracker unchanged.
    \item A humanoid evasion mechanism that selects and times evasive maneuver primitives using onboard depth and body state and coordinates transitions from ongoing motion into evasion and back to the current task reference.
    \item Evaluations across diverse task sources and three frozen whole-body trackers (walking transfer from SONIC to GMT and TWIST2), quantifying evasion success, tracking recovery during walking, manipulation task completion, and sensitivity to decision delay, together with depth-triggered evasion demonstrations on a physical Unitree G1.
\end{enumerate}
\begin{figure}[t]
\centering
\includegraphics[width=\columnwidth]{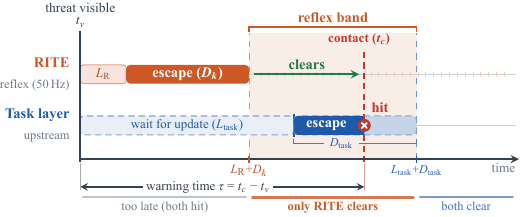}
\vspace{-4pt}
\caption{\textbf{The reflex band.} RITE (a 50\,Hz reflex layer) monitors depth and clears a threat in $L_{\mathrm{R}}+D_k$, whereas an upstream task layer waits until its next update ($L_{\mathrm{task}}$) before escaping in $D_{\mathrm{task}}$. For warning times $\tau=t_c-t_v$ in the shaded band $L_{\mathrm{R}}+D_k \le \tau < L_{\mathrm{task}}+D_{\mathrm{task}}$, only the earlier schedule leaves enough time for the modeled escape.}
\label{fig:band}
\end{figure}

\section{Related Work}\label{sec:related}
\begingroup
\definecolor{okgreen}{HTML}{1E7E34}%
\definecolor{nocrimson}{HTML}{C0392B}%
\definecolor{ritehl}{HTML}{E6F4EA}%
\newcommand{\cmark}{\textcolor{okgreen}{\ding{51}}}%
\newcommand{\xmark}{\textcolor{nocrimson}{\ding{55}}}%

\begin{table*}[t]
\centering\footnotesize
\setlength{\tabcolsep}{5.45pt}
\renewcommand{\arraystretch}{1.12}
\begin{tabular}{lllcccc}
\toprule
\multicolumn{3}{c}{\textbf{Method and setting}} & \multicolumn{2}{c}{\textbf{Response}} & \textbf{Hand-back} & \textbf{Reuse}\\
\cmidrule(lr){1-3}\cmidrule(lr){4-5}\cmidrule(lr){6-6}\cmidrule(lr){7-7}
Method & Hazard & Mechanism & \shortstack{Committed\\escape} & \shortstack{Mid-task\\intervention} & \shortstack{Resumes\\tracking} & \shortstack{Task \& tracker\\frozen} \\
\midrule
Cognetti et al.~\citep{cognetti2016real} & Incoming obstacle & Online footstep/CoM plan & \cmark & \xmark & \xmark & --$^{1}$ \\
BARE~\citep{li2026bare} & Incoming threat & Dedicated policy + library & \cmark & \xmark & \xmark & \xmark \\
Humanoid Dodgeball~\citep{zhang2026humanoid} & Incoming projectile & Dedicated RL + priors & \cmark & \xmark & \xmark & \xmark \\
PAC-MAN~\citep{yang2026pac} & Incoming projectile & Dedicated CBF-RL (depth) & \cmark & \xmark$^{2}$ & \xmark & \xmark \\
Tian et al.~\citep{tian2026learning} & Incoming projectile & Dedicated dodge/recovery RL & \cmark & \xmark & \xmark & \xmark \\
\midrule
Scianca et al.~\citep{scianca2021behavior} & Navigation hazard & Planner behavior switch & \xmark & Nav.$^{3}$ & --$^{3}$ & --$^{1}$ \\
Constrained WBT~\citep{morton2026constrained} & Motion constraints & Input/output safety filter & \xmark & \cmark & \cmark & \cmark \\
Filter-Aware FT~\citep{mohnot2026filter} & Filter constraints & Tracker fine-tuning & \xmark & \cmark & \cmark & \xmark \\
RECAL~\citep{gadde2026collision} & Imperfect targets & Live base/EE adjustment & \xmark & \cmark & \cmark & \cmark \\
CSF~\citep{yang2026csf} & Contextual safety & Runtime shield on tracker & \xmark & \cmark & --$^{4}$ & \cmark \\
ALERT~\citep{li2026alert} & Nearby human & Low-rank tracker adapters & \xmark$^{5}$ & \cmark & \cmark & Partial$^{6}$ \\
\midrule
\rowcolor{ritehl}
\textbf{RITE (Ours)} & \textbf{Incoming threat} & \textbf{Reference interrupt + residual} & \cmark & \cmark & \cmark~\textbf{Current phase} & \cmark \\
\bottomrule
\end{tabular}
\par\smallskip
\begin{minipage}[t]{.49\textwidth}\footnotesize\raggedright
$^{1}$ Classical controller without a learned whole-body tracker.\\
$^{2}$ Dodges from standing and walks back between throws.\\
$^{3}$ Switches navigation behaviors at the planner level.
\end{minipage}\hfill
\begin{minipage}[t]{.50\textwidth}\footnotesize\raggedright
$^{4}$ Redirects the remaining motion to a safe continuation.\\
$^{5}$ Avoids nearby humans through local motion adjustments.\\
$^{6}$ Freezes the tracker backbone and trains low-rank adapters.
\end{minipage}
\caption{\textbf{Pre-contact humanoid evasion and runtime safety.} A committed escape is a whole-body maneuver to evade a fast incoming threat. A check under hand-back denotes resumed reference tracking. RITE returns to the phase the task reference has reached during the escape. The last column requires both the task source and tracker to remain unchanged.}\label{tab:related}
\end{table*}

\subsection{Dynamic Obstacle Evasion in Humanoids}
Time-critical pre-contact evasion requires perceiving an approaching obstacle, confirming its trajectory, and moving the body clear within a tight warning budget governed by sensing latency, decision delay, and robot dynamics~\citep{falanga2019fast}.
For humanoids, Cognetti et al.~\citep{cognetti2016real} demonstrated real-time footstep and center-of-mass trajectory planning to evade approaching obstacles from a standing pose.
More recently, learned controllers have enabled a wider range of whole-body maneuvers.
For example, BARE~\citep{li2026bare} selects protective maneuvers from a retargeted human motion library using link-level collision risk and adapts motion phase to threat urgency, whereas Humanoid Dodgeball~\citep{zhang2026humanoid} combines threat-aware rewards, direction-specific adversarial motion priors, and capture-point recovery to dodge fast projectiles on hardware.
In addition, PAC-MAN~\citep{yang2026pac} pairs per-link control-barrier guidance during training with onboard depth sensing for zero-shot dodgeball deployment on a Unitree G1, and Tian et al.~\citep{tian2026learning} couple onboard monocular vision with dodge and recovery policies for repeated throws.
Complementing pre-contact dodging, ReflexArc~\citep{reflexarc} integrates bottom-up tactile reflexes into whole-body control to mitigate contact forces immediately after physical impact.

Most studies of pre-contact evasion evaluate dodging as a dedicated task, often starting from and returning to a standing pose (Table~\ref{tab:related}).
During an ongoing task, however, both the robot's initial state and the pose it must recover depend on when the threat appears. In a dance, for example, the support foot at takeover and the target pose at hand-back depend on the phase of the choreography.
RITE allows the task reference to advance throughout the escape and returns control to the phase the task has reached.

\subsection{Runtime Safety for Reference-Driven Control}
Within decoupled humanoid architectures that separate high-level task generation from generalist whole-body trackers such as SONIC~\citep{luo2026sonic}, GMT~\citep{chen2026gmt}, and TWIST2~\citep{ze2026twist2}, safety mechanisms can intervene at distinct interfaces.
At the planning level, Scianca et al.~\citep{scianca2021behavior} interrupt navigation with temporary protective behaviors before returning control to a task supervisor.
Several approaches leave the tracker unchanged. Constrained Whole-Body Tracking~\citep{morton2026constrained} filters both input references and control outputs to enforce runtime constraints. RECAL~\citep{gadde2026collision} adjusts collision-prone base and end-effector targets before resuming intended tracking, while Contextual Safety Filtering (CSF)~\citep{yang2026csf} redirects unsafe generated motions into safe continuations on a frozen SONIC tracker.
Other methods modify the tracker itself. Filter-Aware Fine-Tuning~\citep{mohnot2026filter} adapts pretrained trackers to anticipate downstream safety filters, while ALERT~\citep{li2026alert} trains low-rank branches inside frozen tracking backbones for local human avoidance and tracking recovery.

An incoming obstacle, however, can strike a stationary robot even when the reference satisfies all motion constraints. Slowing the nominal motion may therefore leave the robot in the obstacle's path.
RITE instead gives a prepared whole-body escape temporary priority at the reference interface, keeping both the task source and tracker frozen (Sec.~\ref{sec:method}).
The same escape can produce different body trajectories on different trackers. For walking transfer to GMT and TWIST2, we therefore refit the body-prediction templates for each tracker while reusing the decision rule and executor (Sec.~\ref{sec:exp}).
\par\endgroup

\section{Problem Formulation}\label{sec:problem}
A whole-body tracker maps proprioception and a reference window $r_t$ to joint targets.
The window holds the target poses for the next $H$ seconds: 1\,s for SONIC~\citep{luo2026sonic}, about 2\,s for GMT~\citep{chen2026gmt}, and only the current target frame ($H=0$) for TWIST2~\citep{ze2026twist2}.
During normal task execution, the task controller supplies this window, so $r_t=r_t^{\mathrm{task}}$. When an unexpected threat appears, following the same reference may lead to a collision. Given onboard depth, proprioception and the task reference, the robot must decide whether to interrupt the task reference, which escape to execute and when to start. After the escape, the tracker must return to the current phase of the advancing task reference. The choice of escape and its start time both depend on how much warning the robot has before contact.

For a threat $j$ occupying $\mathcal{O}_j(t)$, let $t_v$ denote the time it first becomes visible and $t_c$ the predicted time of contact with the robot's body $\mathcal{B}(t)=\bigcup_{l=1}^{10}\mathcal{B}_l(t)$ (ten collision capsules) if the robot continues following $r_t^{\mathrm{task}}$. The available warning time is $\tau=t_c-t_v$.
Evasion succeeds~if
\begin{equation}
    d_{\min}(t)=\min_l\operatorname{dist}\big(\mathcal{B}_l(t),\mathcal{O}_j(t)\big)>0\quad\forall t
    \label{eq:success}
\end{equation}
and the robot does not fall. We assess tracking recovery by how quickly tracking error returns to its nominal range and task completion by whether the robot achieves its original goal. Task cost is the departure time \mbox{$T=\int\mathbf{1}[\alpha_t>0]\,dt$} (including false triggers), where $\alpha_t\in[0,1]$ is the weight assigned to the protective motion.
The timing model treats escape $k$ as feasible if $L+D_k\le\tau$, where $L$ is the decision delay, from the first frame showing the threat to a decision, including the time to confirm its trajectory, and $D_k$ the time the escape needs to clear the threat's path.
Let $L_{\mathrm{R}}$ and $L_{\mathrm{task}}$ denote the decision delays of RITE and the upstream task controller respectively, and $D_{\mathrm{task}}$ the shortest clearance time among the controller's available escapes. The \emph{reflex~band}
\[
L_{\mathrm{R}}+D_k\le\tau<L_{\mathrm{task}}+D_{\mathrm{task}}
\]
covers warning times for which RITE has enough time to execute escape $k$ but the task controller cannot finish even its fastest escape in time (Fig.~\ref{fig:band}).

\section{Methodology}
\label{sec:method}
\begin{figure*}[t]
  \centering
  \includegraphics[width=0.98\linewidth]{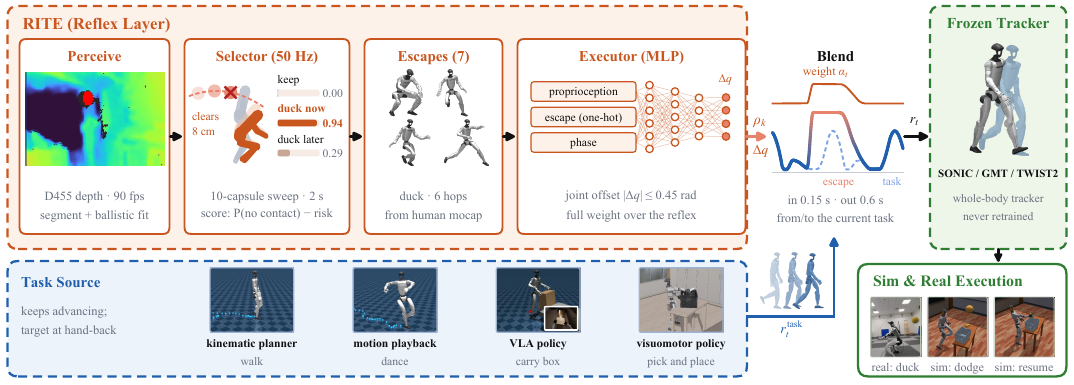}
  \vspace{-4pt}
  \caption{\textbf{RITE at the humanoid motion-reference interface.}
  RITE (orange reflex layer) predicts threat trajectories from head-mounted depth and scores keeping the course against starting one of seven prepared escapes now or later at 50\,Hz.
  Upon commitment, RITE blends the escape $\rho_k$ with weight $\alpha_t$ plus learned joint offsets $\Delta q$ into the advancing task reference $r_t^{\mathrm{task}}$ (blue task source), then blends back to the task's current phase.
  A frozen whole-body tracker (green; SONIC, GMT, or TWIST2) tracks the blended reference $r_t$ in both simulation and physical G1 execution (bottom right).}
  \label{fig:overview}
\end{figure*}

\subsection{Reference Interface}
An upstream task source supplies its reference $r^{\mathrm{task}}_t$ at its own rate, but within the reflex band, waiting for the next update can leave too little time to move clear. RITE therefore intervenes directly in the reference window that the frozen tracker reads at each control step (Fig.~\ref{fig:overview}). During an escape, RITE blends the ongoing reference with the selected motion to form the window
\begin{equation}
    r_t=(1-\alpha_t)\,r^{\mathrm{from}}_t+\alpha_t\,\rho_k(t-t_0),
    \label{eq:blend}
\end{equation}
where $\rho_k$ is escape $k$ started at time $t_0$, and $r^{\mathrm{from}}_t$ is the advancing task reference $r^{\mathrm{task}}_t$, except during a switch, when it denotes the preceding escape. The weight $\alpha_t$ rises to one at takeover and falls back to zero at hand-back.
Blending acts on joint motion and local root posture rather than global horizontal position, so the tracker resumes the task reference from its post-escape location.

\subsection{Collision Prediction}\label{sec:predict}
RITE runs alongside the task source at 50\,Hz (Fig.~\ref{fig:overview}), predicting threat and body motion to score options (Sec.~\ref{sec:decision}) before blending into the reference window (Sec.~\ref{sec:handback}).

\textit{Threat motion.} RITE uses motion cues to detect incoming threats regardless of object class.
A head-mounted D455 depth camera ($87^\circ\times58^\circ$) runs at 90\,fps, faster than the 50\,Hz loop, so more frames enter the fit; camera pose comes from torso/pelvis IMUs, kinematics, and a per-frame fitted ground plane.
After masking the robot's body, points occupying space seen as free 0.1--0.4\,s earlier are marked dynamic, and RITE tracks the nearest dynamic cluster.
Ballistic and constant-velocity models are fitted over the last 0.28\,s, and the selected model (Appendix~\ref{app:settings}) predicts the visible surface $\mathcal{O}_j(s)$ over the next 2\,s with uncertainty
\begin{equation}
    \sigma(s)=\sigma_0+\sigma_t\,s
    \label{eq:sigma}
\end{equation}
growing with lead time $s$ ($\sigma_0=0.03$\,m, $\sigma_t=0.05$\,m/s in simulation; $0.08$\,m, $0.15$\,m/s on the robot).
The free-space test and trajectory fit share depth frames, so their observation windows overlap.
RITE's decision delay $L_{\mathrm{R}}\approx0.3$\,s thus stems mainly from trajectory confirmation over the free-space history and 0.28\,s fit rather than perception latency ($\approx22$\,ms in simulation, 17\,ms on the robot).

\textit{Body motion.} RITE uses seven whole-body escapes prepared offline, comprising a duck and, to either side, a hop, diagonal back-hop, and diagonal forward-hop.
These motions are extracted from BONES-SEED~\citep{bonesseed} and refined for the frozen tracker{}. Their clearance times $D_k$ span 0.22\,s (duck) to 0.52\,s (diagonal back-hop). Appendix~\ref{app:timing} reports the calibration and the separate arm guard.
RITE evaluates keeping the reference, starting escape $k$ now, or starting $k$ after $d\in\mathcal{D}=\{0.08,\dots,1.0\}$\,s.

For \emph{keep}, the main SONIC simulation extrapolates the current capsules at the horizontal base velocity. The physical G1 uses forward kinematics on available future task poses. During evasion, both use the active template (Appendix~\ref{app:settings}).
Because the frozen tracker does not reproduce $\rho_k$ exactly, RITE fits a linear model of closed-loop execution (tracker plus executor) from simulated rollouts on training motions---one template set for walking/everyday actions and one for dances---predicting each capsule's displacement from onset state,
\begin{equation}
    \mathcal{B}_l(t_0+s)=\mathcal{B}_l(t_0)+W_{k,l}(s)\,f,
    \label{eq:template}
\end{equation}
where $s$ is elapsed time since $t_0$, $f=[1,v_x,v_y,p_{\mathrm{ank}}]^{\top}$ encodes horizontal velocity and root-relative ankle positions at $t_0$, $W_{k,l}(s)$ is fitted by least squares, and its residual gives uncertainty $\sigma_{\mathrm{tmpl},l}(s)$.
The same rollouts provide per-escape fall and joint-speed-limit probabilities, and a second model covers escape switching.

\textit{Clearance.} For the same predicted gap, a larger template residual reduces confidence in clearance.
To estimate clearance, RITE divides the gap from capsule $l$ to the nearest predicted threat by the combined uncertainty,
\begin{equation}
    z_l=\min_{s,\,j}\frac{\operatorname{dist}\big(\mathcal{B}_l(s),\mathcal{O}_j(s)\big)}{\sqrt{\sigma(s)^2+\sigma_{\mathrm{tmpl},l}(s)^2}},\qquad
    P_l=\operatorname{sigmoid}(1.7\,z_l),
    \label{eq:clear}
\end{equation}
where $\operatorname{sigmoid}(1.7z)\approx\Phi(z)$, so $P_l$ is a clearance score approximating the probability that capsule $l$ stays clear over the horizon; $P_{\mathrm{head}}$ uses the head capsule and $P_{\mathrm{clear}}$ combines the minima for forearms and other links (Appendix~\ref{app:settings}).

\subsection{Escape Selection and Timing}\label{sec:decision}
Starting early interrupts the task for longer and commits to a prediction that is still uncertain, while starting late can leave too little time to move clear.
RITE therefore scores every option with one value,
\begin{equation}
    \begin{split}
        V={} & P_{\mathrm{clear}}-w_{\mathrm{head}}(1-P_{\mathrm{head}})                                      \\
             & -w_{\mathrm{fall}}P_{\mathrm{fall}}-\lambda P_{\mathrm{speed}}-c\,\mathbf{1}_{\mathrm{start}},
    \end{split}
    \label{eq:value}
\end{equation}
which rewards keeping the body clear and penalizes a head hit ($w_{\mathrm{head}}=2$), a fall ($w_{\mathrm{fall}}=1$), and a joint over its speed limit ($\lambda=1$). The indicator $\mathbf{1}_{\mathrm{start}}$ is one for any new escape, including a delayed start or a switch, and zero for continuation. Thus $c=0.02$ cancels when comparing immediate and delayed starts.

When no escape is in progress, RITE starts the best immediate escape $k^{*}=\arg\max_k V(k,0)$ only if
\begin{equation}
    V(k^{*},0)>\max\Big\{V(\mathrm{keep}),\ \max_{k,\;d\in\mathcal{D}}V(k,d)\Big\}{}+\epsilon.
    \label{eq:commit}
\end{equation}
The required margin is $\epsilon=0.01$ over both alternatives (Algorithm~1, Appendix~\ref{app:settings}).
If the margin is insufficient, RITE reevaluates 20\,ms later. Each new depth frame updates the trajectory fit. As the prediction horizon shortens, the uncertainty $\sigma$ decreases, allowing RITE to rule out near misses before committing to an escape.

To handle consecutive threats, RITE keeps scoring options during an escape. A switch requires a gain above $\Delta V=0.30$ and must satisfy the timing and ground-contact checks in Algorithm~1 and Table~\ref{tab:settings}. After hand-back, a new threat can trigger a fresh escape.

\subsection{Execution and Hand-Back}\label{sec:handback}
\begin{figure}[t]
\centering
\begin{minipage}{\linewidth}
\small\bfseries
(a) Reference hand-back\par\smallskip
\includegraphics[width=\linewidth]{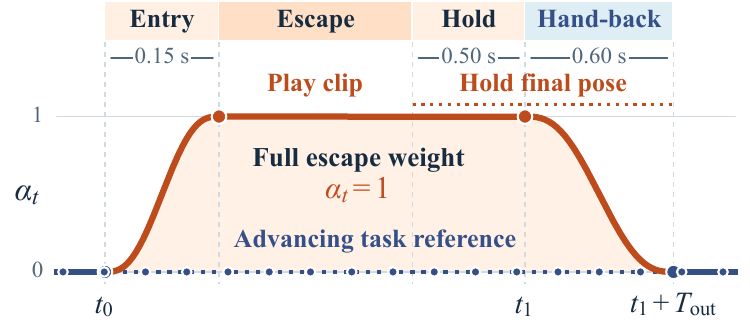}\par\smallskip
(b) Tracking recovery\par
\includegraphics[width=\linewidth]{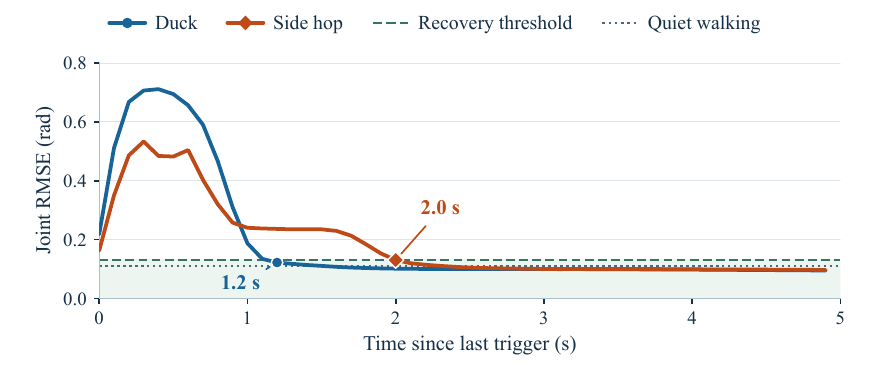}
\end{minipage}
\caption{\textbf{Reference hand-back and tracking recovery.} (a) The task advances through escape and hold (dotted line). Hand-back reduces $\alpha_t$ to zero. Phase widths are schematic. (b) Forward walking with an earlier controller (v1.0, five seeds). Markers show when mean error stays below threshold through 5\,s (Appendix~\ref{app:counts}).}\label{fig:handover}
\end{figure}

Fast takeover leaves more time to evade. A slower hand-back lets the tracker close the gap to the advancing task pose (Fig.~\ref{fig:handover}a). Joint error relative to that pose measures tracking recovery (Fig.~\ref{fig:handover}b).
In Eq.~\eqref{eq:blend}, the weight follows a fixed profile,
\begin{equation}
    \alpha_t=\begin{cases}
        m\big((t-t_0)/T_{\mathrm{in}}\big),    & \text{takeover},        \\
        1,                                     & \text{escape and hold}, \\
        1-m\big((t-t_1)/T_{\mathrm{out}}\big), & \text{hand-back},
    \end{cases}
    \label{eq:alpha}
\end{equation}
where $m(x)=10x^3-15x^4+6x^5$ is the minimum-jerk profile~\citep{hogan1984organizing} on $[0,1]$, $T_{\mathrm{in}}=0.15$\,s for a fresh start, $T_{\mathrm{out}}=0.6$\,s, and $t_1$ is the end of a 0.5\,s hold at the escape's last frame.

While RITE holds the final escape pose, the task reference continues to advance. At $t_1$, RITE begins blending the held pose with the latest task window. As $\alpha_t$ falls to zero, the tracker resumes following the task at its current phase. After a side hop, for example, the robot resumes its gait from its new lateral position.

The fixed blend schedule ignores initial speed and support phase. To adapt the motion to the robot's state, RITE uses a learned \emph{executor} $E_\theta$ that predicts joint angle offsets $\Delta q_t$ at each control step. Let $q_t^{\mathrm{blend}}$ denote the joint positions in the blended window $r_t$ of Eq.~\eqref{eq:blend}. RITE adds $\Delta q_t$ without scaling it by $\alpha_t$. Each offset is bounded by $\pm 0.45$\,rad from takeover through hand-back and zero otherwise. The frozen tracker receives the corrected joint reference
\[
    \Delta q_t=E_\theta(o_t,k,\phi_t), \qquad
    q_t^{\mathrm{ref}}=q_t^{\mathrm{blend}}+\Delta q_t,
\]
where $o_t$ is the tracker's proprioceptive observation, $k$ identifies the escape and $\phi_t$ encodes elapsed time and maneuver phase. These inputs are available onboard without a global position estimate.

Because the executor receives the escape identity $k$ as input, we can use a single MLP with hidden layers of 512, 256 and 128 units for all maneuvers (including the arm guard, Appendix~\ref{app:settings}).
We train this network from scratch with PPO~\citep{schulman2017ppo} in Isaac Lab~\citep{nvidia2025isaaclab}, rewarding the robot for reaching the escape pose, staying upright and resuming task tracking after hand-back.

\section{Experiments}
\label{sec:exp}
\subsection{Experimental Setup}
\label{sec:setup}
We evaluate whether RITE transfers across motion sources and frozen trackers, how its timing decisions affect evasion, and whether the robot can resume its original task after an interruption. We further analyze failure modes and evaluate the complete system on a physical Unitree G1.
Simulation runs on a 29-DoF G1 at 50\,Hz with a simulated D455 matching the robot's mount, frame rate, and noise (about 22\,ms perception delay): the four SONIC motion sources run in Isaac Lab, $\Psi_0$, GMT, and TWIST2 in MuJoCo~\citep{todorov2012mujoco}, and SUGARv2 on Isaac Lab's MuJoCo-Warp backend.
The task sources are standing, omnidirectional walking from SONIC's kinematic planner, everyday actions, and dances, evaluated on actors and trajectories not used for training, and two closed-loop visual loco-manipulation policies: the vision--language--action model $\Psi_0$~\citep{wei2026psi_0} carrying a box in SIMPLE~\citep{wei2026simple}, and SUGARv2~\citep{wu2026sugarv2} picking up and placing objects.
Threats are small balls (flight times 0.7--1.3\,s), low and high bars, and a fast ground-level column, the four classes used to tune RITE; large balls, cardboard boxes, and frisbees are held out.
They arrive from 0 to $135^\circ$ off the heading, alone or two to three in a row, and unless stated otherwise we count those within $45^\circ$ of the front.
In the main simulations, threats follow prescribed trajectories and impart no collision impulse. Contact with a body capsule counts as an evasion failure but need not end the task. Appendix~\ref{app:interaction} tests rigid-body interactions separately.
The primary SONIC motion experiments use three evaluation seeds not used for tuning (4{,}681--5{,}019 frontal encounters per motion source with depth-based RITE, 95\% intervals within $\pm1.5$ points); falls are counted per encounter.
To isolate the effect of reference interruption while keeping the task source and tracker fixed, we compare against the same system without RITE and against RITE with ground-truth threat geometry (GT).

The main avoidance comparisons use the four tuning classes on held-out seeds. We evaluate each condition in a separate batch. The SONIC depth runs use fewer parallel environments. We score only complete encounter windows, so episode termination can also exclude later threats. For manipulation, every evaluated episode contributes to completion, even if it contains no eligible frontal threat. Appendix~\ref{app:counts} gives the denominators and recovery metric. Appendix~\ref{app:ablation} reports executor transfer, consecutive threats and held-out objects.

\subsection{Transfer Across Motions and Trackers}\label{sec:main}
\begin{table}[t]
\centering\footnotesize
\caption{Avoidance across motion sources and frozen trackers with simulated D455. Success is no contact and no fall; GT replaces depth with true threat geometry. RITE and GT use the SONIC-trained executor on all three trackers. Falls refer to depth-based RITE.}\label{tab:main}
\setlength{\tabcolsep}{2.6pt}
\begin{tabular*}{\columnwidth}{@{\extracolsep{\fill}}llcccc@{}}
\toprule
& & \multicolumn{3}{c}{Success (\%)} & RITE Falls\\
\cmidrule(lr){3-5}
Tracker & Task source & No RITE & RITE & GT & (\%)\\
\midrule
SONIC  & Omnidirectional walk & 4.0 & 75.5 & 98.6 & 0.02\\
       & Standing             & 0.3 & 76.7 & 97.3 & 0.04\\
       & Everyday actions     & 6.5 & 66.8 & 93.1 & 0.70\\
       & Dances (held out)    & 6.2 & 64.8 & 92.5 & 0.17\\
\midrule
GMT    & Omnidirectional walk & 2.2 & 47.5 & 74.6 & 3.3\phantom{0}\\
TWIST2 & Omnidirectional walk & 2.1 & 54.4 & 72.1 & 1.8\phantom{0}\\
\bottomrule
\end{tabular*}
\end{table}
Using the same selector parameters, RITE raises success from 0.3--6.5\% to 64.8--76.7\% across the four motion sources with departure times $T$ of 0.75--1.20\,s (Table~\ref{tab:main}). With true threat geometry, success reaches 92.5--98.6\%. The gap reflects depth segmentation, motion estimation, and the resulting escape decisions. Success falls with shorter warning times (Fig.~\ref{fig:main}a), and with depth it drops beyond the camera's field of view (Fig.~\ref{fig:main}b).

With GMT and TWIST2 in place of SONIC, we re-recorded only the tracker-specific body-prediction templates. RITE raises avoidance success from $\sim$2\% to 47.5\% and 54.4\% with depth. In the same walking trials, GMT and TWIST2 have higher fall rates (3.3\%, 1.8\%) than SONIC (0.02\%). Even with true threat geometry, avoidance success during walking remains lower on GMT (74.6\%) and TWIST2 (72.1\%) than on SONIC (98.6\%).

With reference interruption active and the learned joint offsets disabled, depth-based avoidance reaches 72.6\% on SONIC, 56.8\% on GMT and 55.4\% on TWIST2 (Table~\ref{tab:apptransfer}). Enabling the executor improves the observed rate on SONIC by 2.9 percentage points but lowers it on GMT and TWIST2 by 9.3 and 1.0 points, respectively. The templates are fitted separately for each executor setting, so both motion selection and execution can change.

In sequences of three threats spaced 0.2--1.0\,s apart, RITE avoids 69.6--73.8\% of the second and third, against 75.5--77.0\% of the first. Held-out large balls, boxes, and frisbees are avoided in 46--49\% of encounters with depth, against 2--6\% without RITE. This generalization is consistent with RITE's reliance on motion cues rather than object categories.

\subsection{Timing Ablations and Decision Delay}\label{sec:ablation}
\begin{figure}[t]
\centering
\includegraphics[width=\linewidth]{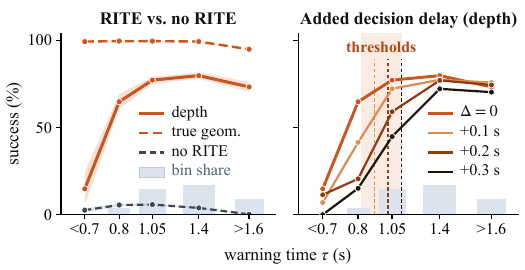}\\[-2pt]{\footnotesize (a) Frontal threats by warning time}\\[3pt]
\includegraphics[width=\linewidth]{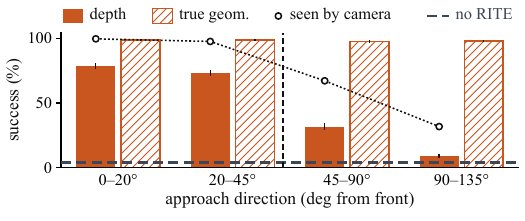}\\[-2pt]{\footnotesize (b) All threats by approach direction}
\vspace{-3pt}
\caption{Avoidance on omnidirectional walking. (a) Success against warning time for frontal threats (light-gray bars show bin frequencies for depth at $\Delta=0$, scaled by 0.45). Left: depth, true geometry (95\% confidence bands), and no RITE. We use a normal approximation for the pooled binomial proportion below 0.7\,s and a cluster bootstrap for the other bins. Right: depth with added decision delay $\Delta$; shading spans the range of timing thresholds $L_{\mathrm{R}}+\Delta+D_{\max}$ (0.82--1.12\,s). From left to right, dashed lines mark 0.92, 1.02 and 1.12\,s for $\Delta=0.1$, $0.2$ and $0.3$\,s. (b) Success by approach direction (95\% error bars): flat under true geometry, while depth follows visibility and drops beyond the D455's $87^\circ$ field of view (vertical dashed line at $43.5^\circ$).}\label{fig:main}
\end{figure}
\begin{table}[t]
\centering\footnotesize
\caption{Ablations on omnidirectional walking with the simulated D455. False/min counts escapes started per minute while no threat is in flight.}\label{tab:ablation}
\setlength{\tabcolsep}{2.5pt}
\begin{tabular*}{\columnwidth}{@{\extracolsep{\fill}}lcccc@{}}
\toprule
Variant & Succ. & Falls & $T$ (s) & False/min\\
\midrule
RITE                                   & 75.5 & 0.02 & 0.77 & 0.80 \\
Fixed lead, no latest commitment & 55.9 & 0.06 & 0.93 & 1.44 \\
No switching during an escape          & 70.5 & 0.02 & 0.67 & 0.25 \\
\bottomrule
\end{tabular*}
\end{table}
In the timing ablation, a fixed lead before predicted contact, tuned on a separate seed, replaces latest commitment. This lowers success from 75.5\% to 55.9\% and raises false escapes from 0.80 to 1.44 per minute (Table~\ref{tab:ablation}); camera pose error and depth noise are plausible contributors to false triggers. Forbidding switches lowers avoidance success on the second and third threats in each sequence from 69.6--73.8\% to 54.8--62.9\%. Switching also increases time away from the task reference (0.77 vs.\ 0.67\,s) and the false trigger rate (0.80 vs.\ 0.25 per minute; Table~\ref{tab:ablation}).

\label{sec:delay}Even when the selector accounts for the injected delay, RITE's avoidance success falls by \LatencyCost{} per 100\,ms of added decision delay on average over $\Delta=0$--0.3\,s (Fig.~\ref{fig:main}a, right). A fixed 0.1\,s delay costs 4.1 percentage points. Linear interpolation between 0.2 and 0.3\,s gives an estimated loss of 14 points at 0.24\,s. For comparison, if threats arrive uniformly across each update cycle, the mean wait until the next update is 0.25\,s for SONIC's 0.5\,s walking replanning cycle and 0.24\,s for $\Psi_0$'s 0.48\,s action chunks.

For $\Delta=0.1$--0.3\,s, encounters with $\tau<L_{\mathrm{R}}+\Delta+D_{\max}$ ($L_{\mathrm{R}}\approx0.3$\,s, $D_{\max}=0.52$\,s) account for only 12--33\% of all encounters but 74--81\% of the loss in avoidance success (Table~\ref{tab:delay}). This concentration is consistent with the predicted sensitivity to delay near the reflex band, although the upper bound also includes cases where neither schedule leaves enough time to evade.

\begin{table}[t]
\centering\footnotesize
\caption{Decision delay in simulated walking. We measure warning time $\tau$ from first visibility to arrival at the aim point and use the full flight time for threats that never enter view. Nominal arrival at the aim point serves as a proxy for the predicted contact time in Sec.~\ref{sec:problem}. The last two columns give the shares of encounters and of success loss with $\tau<0.82\,\mathrm{s}+\Delta$.}\label{tab:delay}
\begin{tabular*}{\linewidth}{@{\extracolsep{\fill}}rrrrr@{}}
\toprule
$\Delta$ (s) & $n$ & Success (\%) & Encounters (\%) & Loss (\%)\\
\midrule
0 & 5019 & 75.5 & -- & --\\
0.1 & 5122 & 71.4 & 11.7 & 74.2\\
0.2 & 5200 & 64.7 & 20.9 & 81.3\\
0.3 & 5025 & 57.0 & 32.8 & 75.8\\

\bottomrule
\end{tabular*}
\end{table}

\subsection{Avoidance Failure Analysis}
\begin{figure}[t]
\centering
\includegraphics[width=\linewidth]{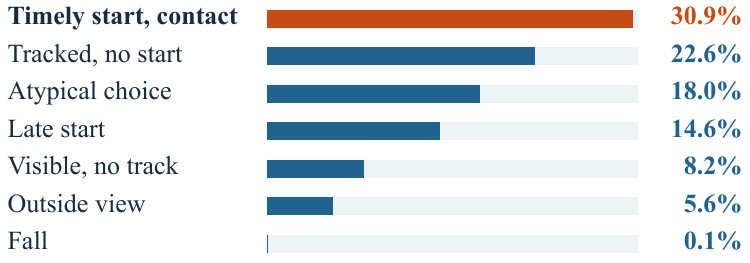}
\caption{Each of the 1,228 failed frontal encounters during simulated walking contributes to one category. A threat counts as tracked if a track comes within 0.5\,m of its true surface during the encounter. A start is late if the time remaining is shorter than the selected motion's clearance time $D_k$. A choice is atypical if the maneuver and direction together account for fewer than 5\% of GT starts for the same threat class, aim point and approach side.}\label{fig:failures}
\end{figure}

RITE failed in 1,228 of 5,019 frontal encounters during walking (Fig.~\ref{fig:failures}). Only 13.8\% of failures involved threats that stayed outside the camera's field of view (5.6\%) or were visible but never tracked (8.2\%). In another 37.2\%, RITE tracked the threat but either never initiated an escape (22.6\%) or started too late for the selected motion to clear the threat's path (14.6\%).

The largest failure category (30.9\%) consisted of collisions despite a timely start. In a further 18.0\% of failures, RITE chose a maneuver and direction rarely selected under true geometry for comparable threats. Falls accounted for just 0.1\% of failures. Once RITE tracks a threat, successful avoidance depends on both timely action and sufficient clearance along the predicted trajectory.

\subsection{Tracking Recovery and Task Completion}
\begin{figure*}[t]
\centering
\includegraphics[width=0.97\linewidth]{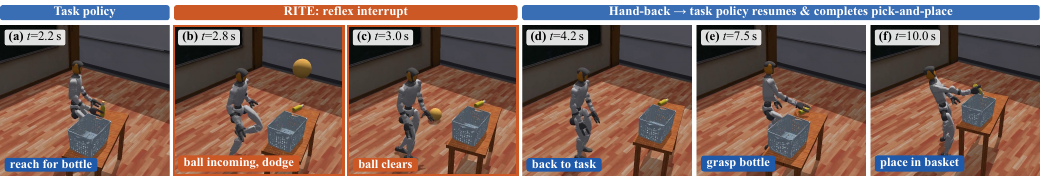}
\vspace{-1pt}
\caption{\textbf{Closed-loop loco-manipulation interruption and recovery (SUGARv2 in simulation).}
While reaching for the bottle \textbf{(a)}, RITE triggers a step-back escape from onboard depth \textbf{(b--c)}; after hand-back, unchanged SUGARv2 recovers from displacement \textbf{(d)}, grasps the bottle \textbf{(e)}, and completes placement \textbf{(f)}. When the robot faces threats empty-handed, it completes 97.1\% of tasks with RITE (97.9\% without threats).}
\label{fig:sugarv2}
\end{figure*}

\begin{table}[t]
\centering\footnotesize
\caption{Closed-loop loco-manipulation on frozen SONIC with simulated D455 (frontal encounters from four classes for evasion, all episodes for completion). Task completion is reported without threats (No thr.), with threats and no RITE (None), and with RITE; GT was not run on preliminary $\Psi_0$ trials.}\label{tab:locomanip}
\setlength{\tabcolsep}{2.4pt}
\begin{tabular*}{\columnwidth}{@{\extracolsep{\fill}}lcccccc@{}}
\toprule
& \multicolumn{3}{c}{Evasion (\%)} & \multicolumn{3}{c}{Task comp.\ (\%)}\\
& \multicolumn{3}{c}{\scriptsize Four classes, frontal} & \multicolumn{3}{c}{\scriptsize All episodes}\\
\cmidrule(lr){2-4}\cmidrule(l){5-7}
Policy & None & RITE & GT & No thr. & None & RITE\\
\midrule
SUGARv2 & 5.8 & 53.4 & 76.9 & 97.9 & 98.2 & 97.1\\
$\Psi_0$ (carry box) & 0.0 & 70.6 & -- & 45.0 & 36.7 & 20.0\\
\quad\scriptsize\textit{(counts)} & \scriptsize(0/17) & \scriptsize(12/17) & & \scriptsize(9/20) & \scriptsize(11/30) & \scriptsize(6/30)\\
\bottomrule
\end{tabular*}
\end{table}
In the broader RITE walking evaluation, joint tracking error returns to its quiet-walking range about \DuckRecoveryTime{} after a duck trigger and \HopRecoveryTime{} after a side-hop trigger. In a separate study with an earlier controller (Fig.~\ref{fig:handover}b), ducks show higher peak error but faster recovery than side hops (1.2 versus 2.0\,s).

Grasping after an escape requires hand--object alignment. Both loco-manipulation policies reuse the Isaac Lab escape library, selector, and SONIC templates directly across backends without re-recording or retraining (Table~\ref{tab:locomanip}). For empty-handed reaches with SUGARv2 (Fig.~\ref{fig:sugarv2}), RITE raises evasion success from 5.8\% to 53.4\% while completion stays at 97.1\% (vs.\ 97.9\% without threats and 98.2\% without RITE, since contact does not auto-terminate simulation). SUGARv2 completes four fewer tasks with RITE (373/384 vs.\ 377/384). Neither group records a fall in the scored frontal encounters. In a separate rigid-body test, RITE reduces the number of episodes with less than 2\,cm of clearance from 274 to 140 out of 384, while falls rise from zero to seven (Table~\ref{tab:interaction}).

In preliminary $\Psi_0$ box-carrying trials ($n=17$ frontal threats over 30 episodes), RITE avoids 12/17 threats (70.6\%) against 0/17 without RITE, while task completion drops from 11/30 (36.7\%) to 6/30 (20.0\%). Avoidance is 8/9 before pickup and 4/8 during carrying. Although rapid maneuvers can destabilize the grasp or dislodge held objects, completion drops more before pickup (4/15 to 0/15) than during carrying (7/15 to 6/15, Table~\ref{tab:recovery}). Because hand-back restores posture without correcting global displacement, $\Psi_0$ may struggle to grasp the box. In Fig.~\ref{fig:sugarv2}, SUGARv2 compensates for this displacement by adjusting its reach after stepping back.

\begin{table}[t]
\centering\footnotesize
\caption{$\Psi_0$ box carrying. Denominators count frontal threats (four classes) and task episodes (all classes), respectively.}\label{tab:recovery}
\setlength{\tabcolsep}{2pt}
\begin{tabular*}{\linewidth}{@{\extracolsep{\fill}}lcccc@{}}
\toprule
& \multicolumn{2}{c}{Threats avoided} & \multicolumn{2}{c}{Tasks completed}\\
& \multicolumn{2}{c}{\scriptsize Four classes, frontal} & \multicolumn{2}{c}{\scriptsize All episodes}\\
\cmidrule(lr){2-3}\cmidrule(l){4-5}
Threat timing & No RITE & With RITE & No RITE & With RITE\\
\midrule
Before pickup & 0/9 & 8/9 & 4/15 & 0/15\\
During carrying & 0/8 & 4/8 & 7/15 & 6/15\\
\bottomrule
\end{tabular*}
\par\smallskip
\begin{minipage}{\linewidth}\footnotesize
Across all seven classes, $\Psi_0$ avoided 0/27 frontal threats without RITE and 15/28 with RITE. The only fall occurred before pickup with RITE.
\end{minipage}
\end{table}

\subsection{Real-World Experiments}\label{sec:physical}
The physical G1 carries the same D455 at 90\,fps and runs SONIC's C++ deployment at 50\,Hz. Median frame-to-decision latency is 17\,ms including 4\,ms for scoring. The 95th percentile (19\,ms) fits within one 20\,ms control period (Appendix~\ref{app:robot}).

We evaluate 30 encounters (10 each during standing, walking, and dancing) with incoming threats---large and small balls, foam blocks, frisbees, cardboard boxes, swung foam bars, and a camping wagon---launched or pushed from 3--6\,m, judging contact manually from video.

RITE interrupts all three tasks with side hops and ducks. In one continuous trial, the robot resumes walking after a side hop and again after a duck (Fig.~\ref{fig:teaser}a). In a five-throw sequence, it stays upright after the first throw hits its right arm and evades the next four (Fig.~\ref{fig:teaser}f).

Across the 30 physical trials, RITE avoids 22 threats (73.3\%) with zero falls. This rate closely matches the equally weighted average for simulated depth (72.3\%, Table~\ref{tab:main}), despite differences in object types and trajectories. Video review of the eight failures suggests that insufficient warning time on fast throws and inaccurate trajectory fits can lead to suboptimal escapes.

\section{Discussion and Limitations}
\label{sec:discussion}
\begingroup
\paragraph{Time budget and action choice}
Waiting can improve a trajectory fit and let a near miss pass without intervention, but delay---whether from confirmation latency $L_{\mathrm{R}}$, added decision delay $\Delta$, or deferral under latest commitment---does not act merely as a binary threshold on whether an escape can start. Because maneuver $k$ requires $D_k \le \tau_{\mathrm{rem}}$ to clear its target region within the remaining warning time $\tau_{\mathrm{rem}}$ (Sec.~\ref{sec:problem}), additional delay progressively shrinks the feasible set of evasive maneuvers $\{k : D_k \le \tau_{\mathrm{rem}}\}$, eliminating larger-displacement motions first. For example, a duck requires about $D_k = 0.22$\,s compared with $0.48$\,s for a side hop (Appendix~\ref{app:timing}). At $\tau_{\mathrm{rem}} = 0.35$\,s, the lateral hop is no longer feasible; the shorter duck still fits the time budget but offers little protection against a low obstacle. This contraction of the feasible action set helps explain both why added delay degrades avoidance sharply below $L_{\mathrm{R}}+\Delta+D_{\max}$ (Sec.~\ref{sec:delay}) and why a timely start---or an atypical maneuver choice---in Fig.~\ref{fig:failures} can still end in contact.

\paragraph{From reference recovery to task recovery}
Walking illustrates the distinction between \emph{motion-tracking recovery} and \emph{task-semantic recovery}. Blending back to $r_t^{\mathrm{task}}$ restores local posture even if a hop shifts the robot off its planned path. Grasping also requires the hand to align with a fixed object. In SUGARv2, closed-loop visual feedback lets the upstream policy adjust after an empty-handed escape and maintain \HOITaskCompletionRate{} completion (Table~\ref{tab:locomanip}). In the preliminary $\Psi_0$ box-carrying trials, completion drops with RITE---most sharply before pickup (Table~\ref{tab:recovery})---although the low threat-free baseline (9 of 20) leaves open how much stems from post-escape displacement, grasp disruption, or underlying task difficulty. How the upstream policy should compensate for displacement after an escape remains an open question.

\paragraph{Scope of the results}
The benefit of an early decision depends on what the robot can see and where it can move. Avoidance declines outside the head camera's $87^\circ$ field of view (Fig.~\ref{fig:main}b). Even when RITE predicts the incoming trajectory accurately, the selector checks clearance from the moving object alone. A side hop that clears the object may land near furniture. The delay sweep isolates the cost of waiting under fixed added delays (Sec.~\ref{sec:delay}). With a periodic planner, that cost will also depend on when a threat appears within the update cycle.
\par\endgroup

\section{Conclusion}
\label{sec:conclusion}
We presented RITE, a reflex layer that interrupts the motion reference between a task source and a frozen whole-body tracker to evade sudden threats.
Across diverse tasks and three frozen trackers, reference interrupts enabled shared evasion without retraining either the task source or the tracker. Decision delay reduced avoidance mainly below the predicted reflex-band upper envelope. On a physical G1, depth-triggered escapes avoided 22 of 30 incoming threats with zero falls.
In simulated walking, tracking accuracy recovered without explicit correction of global position. Our preliminary manipulation trials suggest that task completion after an escape may depend in part on how well the upstream policy compensates for the resulting displacement.

Key limitations are the single head camera's field of view, threat-only collision checks without surrounding scene awareness, and object-drop risk when evading mid-carry.
Replaying the same threats at different points in the planning cycle could show when independent interrupts improve evasion over periodic updates at the same reference interface. Beyond walking, closed-loop loco-manipulation trials on the physical G1 could test whether reporting displacement to the upstream policy at hand-back helps the robot adjust its reach, maintain its grasp, and place objects accurately.

\section*{Acknowledgments}
Motion Data by \href{https://bones.studio/}{Bones Studio}.

\renewcommand{\bibfont}{\footnotesize}
\setlength{\bibsep}{0pt}

\onecolumn
\appendices
\begingroup

\newcommand{\apphead}[1]{\par\medskip\noindent\textbf{#1}\enspace}
\newcommand{\apptab}[2]{\captionof{table}{#1}\label{#2}}
\newcommand{\appfig}[2]{\captionof{figure}{#1}\label{#2}}
\section{Implementation and Training Details}\label{app:settings}
\begingroup\linespread{0.97}\small
\renewcommand{\apphead}[1]{\par\smallskip\noindent\textbf{#1}\enspace}
\noindent\textbf{Evaluation motions.}
We split motions by performer, keeping mirrored clips with their originals. Everyday actions from BONES-SEED~\citep{bonesseed} include looking around, turning, jogging sideways and lifting a crate. The seven dances by five held-out performers comprise six BONES-SEED clips (including a slide, a twist step and a country heel-and-toe step) and SONIC's \emph{dance\_in\_da\_party} example.

\apphead{Fitting the body templates.}
For the SONIC walking templates, 2,048 environments over 2,500 steps each yielded 35,980 events (190 falls, seed 151). Random starts during ongoing motion included a planned switch with probability 0.5. A switch ends one recording and starts another. We fit separate models for fresh starts and switches using complete, fall-free trajectories.

For each capsule endpoint, Eq.~\eqref{eq:template} predicts displacement in the initial heading frame from $[1,v_x,v_y,x_L,z_L,x_R,z_R]^\top$, with root-relative ankle coordinates. Template uncertainty is the RMS residual norm over both endpoints and fitted events at each time offset. Complete events and falls contribute to estimates of fall frequency and peak joint speed reaching 30\,rad/s. Interrupted recordings are excluded.

\apphead{Executor inputs.}
In SONIC training, ten proprioceptive frames supply $10\times93=930$ of the 943 inputs. Each frame contains base angular velocity, gravity direction, 29 joint positions, 29 joint velocities and the previous 29-D action. We append an 8-D one-hot action code (including the arm guard), elapsed time divided by 2\,s and clipped to $[0,2]$, and a 4-D one-hot phase code (entry, motion, hold, release). We standardize inputs and clip to $[-5,5]$. Three ELU layers (512, 256, 128) and a linear head yield $a$, with $\Delta q=0.15\,\mathrm{clip}(a,-3,3)$ rad through hand-back. Only the critic and reward use privileged simulation data. Each frame uses its own timestamp for blending. At each control step, the executor adds the same predicted offset $\Delta q_t$ to every frame in the window.

\apphead{PPO training on frozen SONIC.}
After 0.5--1.5\,s of task motion we sample an action, a playback speed from $\{1,1.15,1.3\}$ and a hold duration from $\{0.25,0.50\}$\,s. Half the starts allow a planned switch. PPO uses Adam~\citep{kingma2015adam} with five epochs, four minibatches per epoch, clipping at 0.2, discount 0.99, GAE~\citep{schulman2016gae} parameter 0.95 and target KL divergence 0.01. The implementation defaults to an initial learning rate of $3\times10^{-4}$, 24 steps per rollout and the reward weights in Table~\ref{tab:appreward}. Selection by reach rate minus five times fall rate minus hand-back error gave checkpoint 2,600.

\medskip\noindent\begin{minipage}{\linewidth}
\centering\small\renewcommand{\arraystretch}{0.94}
\apptab{Executor reward terms. The selector uses a separate score at inference (Eq.~\eqref{eq:value}).}{tab:appreward}
\begin{tabular*}{\linewidth}{@{\extracolsep{\fill}}lp{.766\linewidth}@{}}
\toprule
Term & Per-step contribution or event reward\\
\midrule
Action progress & $0.1\,\mathrm{clip}(m/h,-1,1)$ through hold, where $m$ measures head lowering, directed pelvis travel or wrist elevation, and $h$ scales the action goal.\\
First reach and fall & $10\max(0,1-t/(1\,\mathrm{s}))$ once at first reach, and $-30$ on fall termination.\\
Posture & $0.1[\exp(-(e/0.25)^2)-0.5e_{\rm arm}-0.5|e_{\rm yaw}|]$ during execution. Errors are joint and arm RMS deviations and waist yaw error from the uncorrected blend.\\
Return to task & $-0.1$ times joint RMS error against the advancing task during release and for 1\,s thereafter.\\
Effort and slip & Subtract the mean squared excess of normalized torque magnitude above 0.8 when limits are available, and $0.5$ times horizontal support-foot speed during stance.\\
Joint speed & $-0.1\max(0,v-25)-5\mathbf{1}[v>30]$ for maximum absolute joint speed $v$ in rad/s.\\
Regularization & During execution, $+0.02-0.02\,\mathrm{mean}(a^2)-0.05\,\mathrm{mean}((a-a_{\rm prev})^2)$. The penalty on $\|\Delta q\|_2^2$ ramps from zero to one over the last 0.2\,s.\\
\bottomrule
\end{tabular*}
\end{minipage}

\apphead{Depth processing in simulation.}
At 90\,Hz, we test each point for free space at lags of 9, 18, 27 and 36 frames. A point must pass at least two tests. We retain points in 0.20\,m cubic voxels containing at least three passing points. The cluster includes retained points within 1.3\,m of the mean of the five nearest ones. Fitting requires valid centroids in at least three of the last 25 frames, including the latest.

\apphead{Trajectory selection.}
In the simulation reference configuration, $E_c$ and $E_b$ are mean squared centroid residuals for constant velocity and ballistic motion. We select ballistic motion if $E_b<E_c/2$ and constant velocity if $E_c<E_b/2$. Otherwise we default to constant velocity. In this ambiguous case, we also test the ballistic fit if neither the current horizontal extent nor the remembered lateral extent exceeds 0.8\,m. A ballistic fit that passes this preliminary collision test takes precedence, even if both pass. We score actions against one trajectory.

\apphead{Decision cycle (50\,Hz).}
We use simulated base velocity for SONIC. On G1 we anchor task poses at the pelvis and use task velocity for template features and, if future poses are unavailable, for extrapolation. Delayed starts follow the keep prediction until onset, then add template displacement from current features. We reconsider at each tick.\par\smallskip\noindent\begin{minipage}{\linewidth}
\small
\hrule\smallskip
\textbf{Algorithm 1}\quad Reference interrupt for one control step\par\smallskip\hrule\smallskip
\begin{tabular}{@{}rl@{}}
1 & Read the current task window and body state. Update the threat fit using available depth frames.\\
2 & Predict continuation and evaluate $V_{\rm keep}$. If no threat is tracked, proceed to line 7.\\
3 & Select the best feasible immediate action $k^*$ with score $V_{\rm now}$, using switch templates if active.\\
4 & \textbf{If idle}, compute $V_{\rm later}=\max_{k,d\in\mathcal D} V(k,d)$ and start $k^*$ if $V_{\rm now}>\max(V_{\rm keep},V_{\rm later})+\epsilon$.\\
5 & \textbf{If active at tick entry} and a switch is admissible, replace the action if $k^*$ differs and $V_{\rm now}>V_{\rm keep}+0.30$.\\
6 & If neither test succeeds, continue the current reference.\\
7 & Blend toward the active movement or back to the current task phase. Add the executor offset while active.\\
8 & Send the resulting reference window to the unchanged tracker.\\
\end{tabular}\par\smallskip\hrule
\end{minipage}

\medskip\noindent\begin{minipage}{\linewidth}
\centering\small\renewcommand{\arraystretch}{0.94}
\apptab{Reference implementation settings. The clearance score weights the forearms separately. Any contact counts as failure in evaluation.}{tab:settings}
\begin{tabular*}{\linewidth}{@{\extracolsep{\fill}}ll@{}}
\toprule
Module & Setting\\
\midrule
Depth and prediction & 90\,Hz, 0.1--0.4\,s history, 0.28\,s fit, 2\,s horizon sampled every 0.04\,s\\
Uncertainty $(\sigma_0,\sigma_t)$ & $(0.03,0.05)$ in simulation and $(0.08,0.15)$ on G1 (m, m/s)\\
Delayed starts $\mathcal D$ & 0.08, 0.16, 0.24, 0.36, 0.48, 0.64, 0.80 and 1.00\,s, with idle score margin $\epsilon=0.01$\\
Clearance in Eq.~\eqref{eq:value} & $P_{\rm body}[P_{\rm forearm}+0.5(1-P_{\rm forearm})]$, using separate minima for other links and forearms\\
Switch eligibility & Gap $>0.25$\,s, grounded, excluding 0.06\,s before known takeoff and 0.10\,s after landing\\
Blend durations & Entry 0.15\,s (0.20--0.50\,s for clip switches), hold 0.50\,s, hand-back 0.60\,s\\
\bottomrule
\end{tabular*}
\end{minipage}

\par\endgroup
\clearpage
\section{Escape Primitives and Timing Analysis}\label{app:timing}
\noindent We measure head lowering from standing height for ducks and directed pelvis travel for hops. We compare median time to target (Table~\ref{tab:primitives}) with the time remaining at onset (Table~\ref{tab:appcommit}). The arm guard has no displacement target.

\medskip\noindent\begin{minipage}[t]{.525\linewidth}
\centering\small
\apptab{Movement calibration. Reach is the percentage attaining the target displacement. $D_k$ is the empirical median time to reach it.}{tab:primitives}
\begin{tabular*}{\linewidth}{@{\extracolsep{\fill}}lrrrr@{}}
\toprule
Movement & Goal (m) & $D_k$ (s) & Reach (\%) & $n$\\
\midrule
Duck & 0.25 & 0.22 & 98.9 & 1057\\
Side hop, left & 0.30 & 0.48 & 99.8 & 1046\\
Side hop, right & 0.30 & 0.48 & 99.7 & 1029\\
Diagonal back-hop, left & 0.30 & 0.52 & 99.9 & 1028\\
Diagonal back-hop, right & 0.30 & 0.52 & 100.0 & 1060\\
Diagonal forward hop, left & 0.30 & 0.52 & 99.5 & 1056\\
Diagonal forward hop, right & 0.30 & 0.50 & 99.8 & 1145\\

\bottomrule
\end{tabular*}
\end{minipage}\hfill
\begin{minipage}[t]{.455\linewidth}
\centering\small\setlength{\tabcolsep}{2pt}
\apptab{Movement share and conditional success for 4,499 triggered responses during walking with depth (frontal encounters).}{tab:usage}
\begin{tabular*}{\linewidth}{@{\extracolsep{\fill}}lrrr@{}}
\toprule
Movement & Share (\%) & Success (\%) [95\% CI] & $n$\\
\midrule
Duck & 27.2 & 87.2 [85.4, 89.1] & 1,222\\
Side hop & 32.7 & 84.5 [82.6, 86.3] & 1,472\\
Back-hop & 18.8 & 72.8 [69.8, 75.9] & 847\\
Forward hop & 20.6 & 83.9 [81.5, 86.2] & 929\\
Arm guard & 0.6 & 44.8 [25.0, 63.6] & 29\\

\bottomrule
\end{tabular*}
\end{minipage}

\medskip\noindent RITE selects movements for different threats and initial poses, so the success rates in Table~\ref{tab:usage} do not rank movements under matched conditions. The arm guard was selected only 29 times.

\apphead{Time available at commitment.}
Table~\ref{tab:delay} measures warning time from first visibility. Here we start the clock at the first escape onset for each threat. Both intervals end at nominal arrival at the aim point.

The timing records contain 4,072 first starts with depth and 14,827 with true geometry. Excluding 25 and 5 arm guards, respectively, leaves 4,047 and 14,822 starts for Fig.~\ref{fig:appcommit} and Table~\ref{tab:appcommit}. Each histogram groups starts by the maneuver selected under that observation condition.

\medskip\noindent\begin{minipage}{\linewidth}
\centering
\includegraphics[width=.89\linewidth]{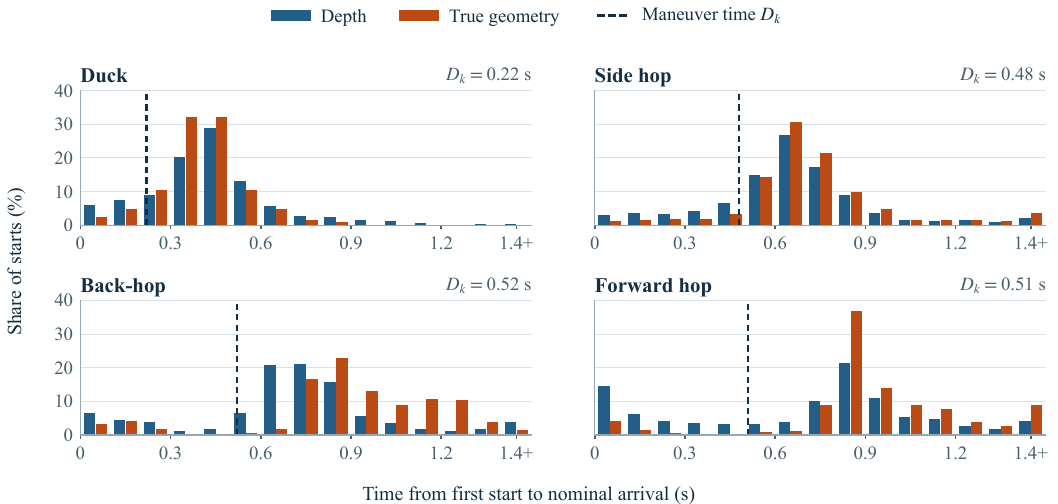}
\appfig{Remaining time at the first start for each maneuver family during simulated walking. Each distribution is normalized within one family and observation condition. Bins span 0.1\,s, with the final bin including all observations at or above 1.4\,s. Dashed lines mark the family timing reference.}{fig:appcommit}
\end{minipage}

\medskip\noindent\begin{minipage}{\linewidth}
\centering\small
\apptab{Time to nominal arrival in seconds, median [interquartile range]. The forward-hop reference is midway between the left and right medians. Counts refer to first starts with timing records.}{tab:appcommit}
\begin{tabular*}{.95\linewidth}{@{\extracolsep{\fill}}lr l r l r@{}}
\toprule
Movement & $D_k$ (s) & Depth & $n$ & True geometry & $n$\\
\midrule
Duck & 0.22 & 0.417 [0.322, 0.518] & 1175 & 0.400 [0.341, 0.468] & 3060\\
Side hop & 0.48 & 0.654 [0.540, 0.764] & 1428 & 0.684 [0.604, 0.795] & 4870\\
Back-hop & 0.52 & 0.723 [0.605, 0.847] & 806 & 0.890 [0.781, 1.111] & 2515\\
Forward hop & 0.51 & 0.804 [0.303, 0.929] & 638 & 0.887 [0.827, 1.084] & 4377\\

\bottomrule
\end{tabular*}
\end{minipage}

\apphead{How timing varies by action.}
With depth, the median time remaining at onset is 0.417\,s for a duck and 0.654\,s for a side hop. Forward hops have the widest interquartile range. Of 638 forward hops, 159 begin with less than 0.3\,s remaining and 136 with 0.8--0.9\,s remaining.

\clearpage
\section{Evaluation Protocols and Statistical Uncertainty}\label{app:counts}
\noindent\textbf{Scoring units.}
Table~\ref{tab:intervals} includes complete encounters with small balls, low bars, high bars and ground-level columns at $|\mathrm{azimuth}|<45^\circ$. Contact or a fall during the observation window counts as failure. We exclude subsequent windows cut short by episode termination.

\medskip\noindent\begin{minipage}{\linewidth}
\centering\small\setlength{\tabcolsep}{3pt}\renewcommand{\arraystretch}{1.14}
\apptab{Frontal avoidance in simulation. Each condition reports success (\%) with a 95\% interval, the number of scored encounters $n$, and the number of contributing clusters $m$. The first four rows and SUGARv2 use SONIC. Both transfer trackers use the executor.}{tab:intervals}
\begin{tabular*}{\linewidth}{@{\extracolsep{\fill}}llrrlrrlrr@{}}
\toprule
& \multicolumn{3}{c}{No RITE} & \multicolumn{3}{c}{RITE with depth} & \multicolumn{3}{c}{True geometry}\\
\cmidrule(lr){2-4}\cmidrule(lr){5-7}\cmidrule(l){8-10}
Setting & Success [95\% CI] & $n$ & $m$ & Success [95\% CI] & $n$ & $m$ & Success [95\% CI] & $n$ & $m$\\
\midrule
Walking & 4.0 [3.8, 4.3] & 32,705 & 6,126 & 75.5 [74.3, 76.7] & 5,019 & 1,508 & 98.6 [98.4, 98.8] & 15,693 & 5,861\\
Standing & 0.3 [0.2, 0.4] & 31,059 & 6,127 & 76.7 [75.5, 78.0] & 4,766 & 1,505 & 97.3 [97.1, 97.6] & 15,531 & 5,806\\
Everyday & 6.5 [6.2, 6.8] & 27,728 & 6,116 & 66.8 [65.5, 68.1] & 4,681 & 1,509 & 93.1 [92.6, 93.4] & 15,172 & 5,754\\
Dances & 6.2 [5.9, 6.5] & 28,088 & 6,107 & 64.8 [63.3, 66.1] & 4,701 & 1,499 & 92.5 [92.1, 92.9] & 15,176 & 5,774\\
GMT & 2.2 [1.7, 2.7] & 2,113 & 48 & 47.5 [42.0, 53.0] & 362 & 48 & 74.6 [72.1, 77.1] & 1,022 & 48\\
TWIST2 & 2.1 [1.7, 2.7] & 3,217 & 48 & 54.4 [50.5, 58.3] & 562 & 48 & 72.1 [70.1, 74.0] & 1,590 & 48\\
SUGARv2 & 5.8 [1.9, 10.7] & 103 & 103 & 53.4 [47.1, 60.2] & 221 & 221 & 76.9 [68.3, 84.6] & 104 & 104\\

\bottomrule
\end{tabular*}
\end{minipage}

\apphead{Sampling across conditions.}
We use seeds 307, 419 and 523 for all four SONIC motion sources. Depth rendering uses fewer parallel environments. We compare conditions across separate, unpaired batches.

\apphead{Uncertainty.}
For Table~\ref{tab:intervals}, we compute percentile intervals from 4,000 cluster bootstrap resamples~\citep{field2007bootstrap}. Each cluster comprises encounters from one seed and environment in Isaac Lab and SUGARv2, or one seed and process for GMT and TWIST2. Figure~\ref{fig:main} uses 1,000 cluster resamples except for the pooled shortest warning-time bin in panel (a).

For Table~\ref{tab:ablation}, the 95\% intervals are 74.3--76.7\% for RITE ($n=5{,}019$), 54.5--57.3\% for fixed lead ($n=4{,}838$) and 69.3--71.8\% without switching ($n=5{,}137$). Departure time and false triggers summarize the walking runs. A repeat with detection logging reproduced 75.5\% success over 5,019 encounters and supplied the 1,228 failures in Fig.~\ref{fig:failures}.

\apphead{Walking recovery.}
At each live simulation step we measure the root mean square joint error against the current frame of the unmodified task reference,
\[
 e(t)=\sqrt{\frac{1}{J}\sum_{j=1}^J(q_j(t)-q_j^{\rm task}(t))^2},\qquad
 t_{\rm rec}=\min\{0.1b\,\mathrm{s}:\ \bar e_i\le 1.1\,e_{\rm quiet}+0.01\,\mathrm{rad}\ \text{for every } i=b,\ldots,49\}.
\]
We group samples by maneuver and average $e(t)$ in 0.1\,s bins following the most recent trigger. Each new trigger resets the clock. The quiet baseline $e_{\rm quiet}$ averages inactive steps with no trigger in the preceding 5\,s. Recovery occurs when the mean error first enters the tolerance band and stays there through the end of the 5\,s window. The current controller recovers in \DuckRecoveryTime{} for ducks and \HopRecoveryTime{} for side hops in the broader walking evaluation. In Fig.~\ref{fig:handover}b (forward walking, v1.0 system with a rule-based selector and an earlier executor), we pool samples across five seeds and both hop directions, weighting bin means by their step counts. The pooled quiet baseline is 0.111\,rad and the threshold is 0.132\,rad.

\apphead{Manipulation outcomes.}
For SUGARv2, each threat condition includes 384 episodes with one scheduled threat each. The no-RITE, depth and GT groups contributed 103, 221 and 104 eligible frontal encounters and completed 377, 373 and 370 tasks, respectively. The threat-free baseline used 512 episodes.

For $\Psi_0$, each threat condition comprises 15 episodes before pickup and 15 during carrying. Exact 95\% binomial intervals~\citep{clopper1934binomial} for completion are 19.9--56.1\% without RITE and 7.7--38.6\% with RITE. In both tasks, avoidance is measured per eligible encounter and completion per episode.

\clearpage
\section{Additional Ablations and Generalization}\label{app:ablation}
\noindent\textbf{Transfer of the executor.}
We keep reference interruption active in both conditions of Table~\ref{tab:apptransfer}. Disabling the executor sets $\Delta q=0$. We fit body-prediction templates separately for each configuration.

\medskip\noindent\begin{minipage}{\linewidth}
\centering\small
\apptab{Walking avoidance with the executor disabled or enabled, in percent [95\% interval]. The last column reports enabled minus disabled in percentage points. GT supplies true threat geometry.}{tab:apptransfer}
\begin{tabular*}{.97\linewidth}{@{\extracolsep{\fill}}lllrlrr@{}}
\toprule
Tracker & Input & Disabled & $n$ & Enabled & $n$ & Difference\\
\midrule
SONIC & Depth & 72.6 [71.3, 73.9] & 4940 & 75.5 [74.3, 76.7] & 5019 & $+2.9$\\
GMT & Depth & 56.8 [51.7, 61.6] & 398 & 47.5 [42.0, 53.0] & 362 & $-9.3$\\
TWIST2 & Depth & 55.4 [51.6, 59.2] & 558 & 54.4 [50.5, 58.3] & 562 & $-1.0$\\
GMT & GT & 77.5 [74.3, 80.4] & 1013 & 74.6 [72.1, 77.1] & 1022 & $-2.9$\\
TWIST2 & GT & 73.1 [70.5, 75.6] & 1553 & 72.1 [70.1, 74.0] & 1590 & $-1.0$\\

\bottomrule
\end{tabular*}
\end{minipage}

\apphead{Switching during consecutive threats.}
We launch three threats at fixed intervals of 0.2, 0.5 or 1.0\,s (Fig.~\ref{fig:appseq}). With switching enabled, avoidance rates are 10.1--16.3 percentage points higher on the second and third threats. Table~\ref{tab:appseq} gives counts by position because early termination can truncate a sequence.

\medskip\noindent\begin{minipage}{\linewidth}
\centering
\includegraphics[width=.96\linewidth]{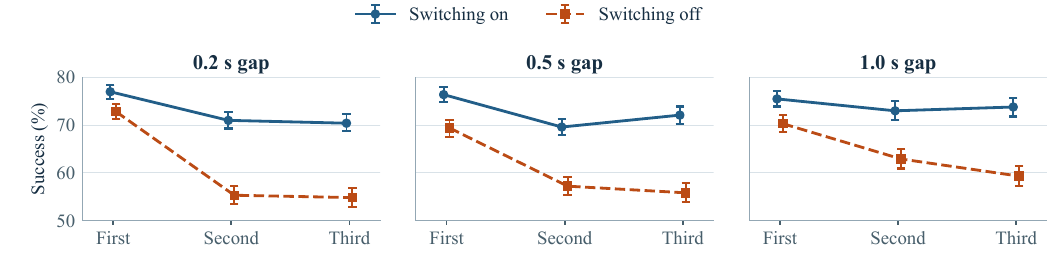}
\appfig{Simulated walking with depth. Error bars show 95\% bootstrap intervals over seed--environment clusters.}{fig:appseq}
\end{minipage}

\medskip\noindent\begin{minipage}{\linewidth}
\centering\small
\apptab{Success in percent [95\% interval] and eligible counts for Fig.~\ref{fig:appseq}. Switching is disabled by setting the required gain to 99.}{tab:appseq}
\begin{tabular*}{\linewidth}{@{\extracolsep{\fill}}rllrlrlr@{}}
\toprule
Gap (s) & Switch & First & $n$ & Second & $n$ & Third & $n$\\
\midrule
0.2 & Off & 72.8 [71.3, 74.4] & 3032 & 55.3 [53.5, 57.2] & 2769 & 54.8 [52.8, 56.9] & 2387\\
0.2 & On & 77.0 [75.5, 78.4] & 2907 & 71.0 [69.3, 72.7] & 2569 & 70.4 [68.7, 72.3] & 2316\\
0.5 & Off & 69.4 [67.6, 71.1] & 2842 & 57.2 [55.3, 59.2] & 2550 & 55.8 [53.9, 57.9] & 2311\\
0.5 & On & 76.4 [74.8, 78.0] & 2772 & 69.6 [67.9, 71.3] & 2528 & 72.1 [70.3, 73.9] & 2261\\
1.0 & Off & 70.3 [68.6, 72.1] & 2677 & 62.9 [60.9, 64.9] & 2297 & 59.3 [57.3, 61.5] & 2060\\
1.0 & On & 75.5 [73.9, 77.2] & 2519 & 73.0 [71.1, 75.0] & 2226 & 73.8 [71.8, 75.7] & 1901\\

\bottomrule
\end{tabular*}
\end{minipage}

\medskip\noindent\begin{minipage}{.51\linewidth}
\centering\small
\apptab{Frontal walking success (\%) by object class. The last three classes were held out during tuning.}{tab:appclass}
\begin{tabular*}{\linewidth}{@{\extracolsep{\fill}}llrrr@{}}
\toprule
Set & Object & No RITE & Depth & GT\\
\midrule
Tuning & Small ball & 10.9 & 67.0 & 99.8\\
Tuning & Foam bar, low & 0.1 & 68.5 & 98.6\\
Tuning & Foam bar, high & 0.1 & 87.9 & 96.8\\
Tuning & Wagon / column & 4.9 & 78.9 & 99.1\\
Held out & Large ball & 2.2 & 49.4 & 98.2\\
Held out & Cardboard box & 2.2 & 46.3 & 97.8\\
Held out & Frisbee & 5.6 & 48.7 & 91.2\\

\bottomrule
\end{tabular*}
\end{minipage}\hfill
\begin{minipage}{.46\linewidth}
\textbf{Held-out objects.}
Across seven classes, RITE with depth avoided 63.8\% of 8,783 frontal threats during walking. Restricting the evaluation to the four tuning classes gives 75.5\% (Table~\ref{tab:intervals}). Table~\ref{tab:appclass} reports aggregate success rates by class. On the three held-out objects, success ranged from 46.3\% to 49.4\% with depth and from 91.2\% to 98.2\% with true geometry. The gap reflects both the trajectory estimates and the actions selected from them.
\end{minipage}

\clearpage
\section{Task Recovery under Physical Interactions}\label{app:interaction}
\noindent Threats followed prescribed paths until nominal clearance fell below 0.25\,m, then interacted as rigid bodies. The 0.43\,kg ball flew freely (flight time 0.7--1.3\,s). The 0.6\,kg bars had gravity compensation and velocity control (60\,N limit for 1\,s). The upright 15\,kg wheeled column had a 150\,N drive limit. We rendered threats in RITE's depth stream and excluded them from the manipulation policies' images. We scored avoidance along the nominal path and contact along the simulated trajectory. For SUGARv2, contact means a gap below 2\,cm to a robot capsule, including near misses. For $\Psi_0$, we used MuJoCo contact events.

\medskip\noindent\begin{minipage}{\linewidth}
\centering\small
\apptab{Four frontal classes in rigid-body simulation. Avoidance and $\Psi_0$ contacts use encounters. Other outcomes use episodes. Parentheses give denominators. SUGARv2 falls are counts per 384 episodes.}{tab:interaction}
\begin{tabular*}{\linewidth}{@{\extracolsep{\fill}}lllrrrr@{}}
\toprule
Policy & Task or phase & Condition & Nominal avoidance & Contact & Falls & Completion\\
\midrule
SUGARv2 & Pick-and-place & No threat & -- & -- & 0 & 99.0\% (384)\\
SUGARv2 & Pick-and-place & No RITE & 9.1\% (384) & 274/384 & 0 & 97.9\% (384)\\
SUGARv2 & Pick-and-place & RITE & 48.3\% (383) & 140/384 & 7 & 95.6\% (384)\\
$\Psi_0$ & Before pickup & No RITE & 0/15 & 6/15 & 0/15 & 4/15\\
$\Psi_0$ & Before pickup & RITE & 13/15 & 5/15 & 0/15 & 0/15\\
$\Psi_0$ & Carrying & No RITE & 0/15 & 8/15 & 0/15 & 2/15\\
$\Psi_0$ & Carrying & RITE & 7/13 & 7/13 & 0/15 & 1/15\\

\bottomrule
\end{tabular*}
\end{minipage}

\medskip
With RITE, the number of SUGARv2 episodes meeting the contact criterion fell from 274 to 140 out of 384 (Table~\ref{tab:interaction}). Completion fell from 97.9\% to 95.6\%, and all-cause falls rose from zero to seven. Neither group dropped an object.

In $\Psi_0$ carrying trials, the robot dropped the box in 6/13 encounters with RITE and 0/15 without it. We sampled one threat class at random per episode. In these small samples, small balls accounted for 5/13 encounters with RITE and 0/15 without it, limiting direct comparison of drop rates. In the separate evaluation with prescribed trajectories (Table~\ref{tab:recovery}), the largest drop in completion occurred before pickup.

\section{Real-World Evaluation Details}\label{app:robot}
\noindent\textbf{Protocol and adjudication.}
We scored contact from video for ten trials each of standing, walking and dancing. The G1 avoided 22 of 30 threats (73.3\%) and stayed upright throughout. Under an independent binomial model with a common success probability, the exact 95\% interval is 54.1--87.7\%.

\apphead{Timing on the robot.}
We measured frame-to-decision latency in one deployment session dominated by dancing, with depth at 90\,Hz and control at 50\,Hz. This interval includes selector scoring, which we also timed separately over 100 escapes (Table~\ref{tab:latency}).

\medskip\noindent\begin{minipage}{\linewidth}
\centering\small
\apptab{G1 processing times (ms). Frame timing describes a single session, while scoring time is measured per escape.}{tab:latency}
\begin{tabular*}{.92\linewidth}{@{\extracolsep{\fill}}llrrr@{}}
\toprule
Measurement & Sample & Median & 95th percentile & 99th percentile\\
\midrule
Depth frame interval & Camera session & 11.1 & --- & ---\\
Frame to decision & 112,179 frames & 17.3 & 18.9 & 19.8\\
Selector scoring & 100 escape records & 4.1 & 5.0 & ---\\
\bottomrule
\end{tabular*}
\end{minipage}

\medskip
The 18.9\,ms 95th percentile describes a single frame. Confirming a trajectory can take several frames, and the selector may defer commitment. The movement times in Appendix~\ref{app:timing} begin at commitment.

\par\endgroup

\end{document}